\documentclass[10pt,letterpaper,twocolumn]{article}

\usepackage[T2A]{fontenc}
\usepackage[utf8]{inputenc}
\usepackage[russian,english]{babel}

\usepackage{amsmath, amssymb, amsthm}
\usepackage{graphicx}
\usepackage{hyperref}
\usepackage{geometry}
\usepackage{xcolor}
\usepackage{enumitem}
\usepackage{booktabs}
\usepackage{multirow}
\usepackage{array}
\usepackage{microtype}
\usepackage{float}
\usepackage{placeins}
\usepackage[numbers,sort&compress]{natbib}

\hypersetup{colorlinks=true,linkcolor=blue,citecolor=blue,urlcolor=blue}

\title{\textbf{smqBERT: A small, specialized encoder for the Kazakh language}}
\author{
Salim Tokhtobayev \\
\textit{Kazakh-British Technical University} \\
\href{mailto:s_tokhtobayev@kbtu.kz}{\texttt{s\_tokhtobayev@kbtu.kz}} \\
\href{mailto:salim09291610@gmail.com}{\texttt{salim09291610@gmail.com}}
}
\date{}

\begin{document}

\twocolumn[
  \maketitle
  \begin{abstract}
  Recent Kazakh language models based on the BERT architecture predominantly rely on conventional architectures such as BERT~\cite{devlin2019bert} and RoBERTa~\cite{liu2019roberta}, which lack several architectural improvements introduced in more recent encoder models. Inspired by ModernBERT~\cite{warner2024modernbert}, we propose a compact monolingual encoder model specifically designed for the Kazakh language. Our approach incorporates modern architectural principles while introducing modifications tailored to the characteristics of Kazakh, an agglutinative language with complex morphological structure~\cite{kessikbayeva2014kazakh}.

  As part of the training pipeline, we construct and clean a large-scale Kazakh text corpus and develop a dedicated tokenizer optimized for Kazakh linguistic patterns. These resources constitute an additional contribution toward improving the availability and quality of Kazakh NLP data. We evaluate the proposed model using a masked language modeling (MLM) evaluation metric introduced in this work and compare it against several existing Kazakh and multilingual BERT-like models. The proposed model demonstrates substantially stronger performance on the proposed MLM metric, achieving the highest score among the evaluated models in aggregate score. These results indicate that incorporating modern encoder architectures, language-specific preprocessing, and a dedicated tokenizer can substantially improve the performance of compact monolingual language models for Kazakh.
  \end{abstract}
  \vspace{1.5em}
]

\section{Introduction}
Many tasks require processing large amounts of text; however, modern specialized BERT-based models, built on the original BERT architecture~\cite{devlin2019bert}, support a context window of only 512 tokens, which is insufficient for large documents. In this work: (1) we propose a pre-trained BPE tokenizer with a 32,000-token vocabulary, fine-tuned on a cleaned and deduplicated dataset; (2) we introduce two large datasets and one small dataset, as well as a dataset for fine-tuning on classification; (3) we present a model with an 8,192-token context.

\section{Corpus and Tokenizer}
\subsection{What should a vocabulary be like?}
To determine an appropriate tokenizer configuration for Kazakh, we selected a subset of 20,000 documents from the training corpus and trained 10 tokenizer configurations. We evaluated two tokenization algorithms, BPE~\cite{sennrich2016bpe} and Unigram~\cite{kudo2018unigram}, using vocabulary sizes of 8K, 16K, 32K, 50K, and 64K tokens for each algorithm~\cite{kudo2018sentencepiece}.
To evaluate different tokenizer configurations, we used a diagnostic set of 30 words to assess both tokenization efficiency and the ability to identify morphologically meaningful components. This is particularly relevant for Kazakh, an agglutinative language where grammatical and semantic information is often expressed through the sequential attachment of affixes to a stem~\cite{kessikbayeva2014kazakh}.
We intentionally disabled the UNK fallback mechanism to directly evaluate tokenizer behavior and identify cases where a configuration failed to adequately represent an input sequence. For each configuration, we analyzed fertility, compression, UNK rate, vocabulary utilization, and morphological segmentation quality. The latter was evaluated using manually annotated morpheme boundaries.
Based on these characteristics, we selected BPE with a vocabulary size of 32,000 tokens as the primary configuration, providing a suitable trade off between sequence length, vocabulary efficiency, and representation of morphologically complex words. The selected tokenizer was subsequently used for model pre-training.

\begin{table*}[t!]
\centering
\caption{Tokenizer evaluation across vocabulary sizes for BPE and Unigram models}
\label{tab:tokenizer-eval}
\resizebox{\textwidth}{!}{%
\begin{tabular}{llccccc}
\toprule
\textbf{Model} & \textbf{Vocab size} &
\textbf{Fertility (tok/word)} &
\textbf{Compression (char/tok)} &
\textbf{UNK rate (\%)} &
\textbf{Vocab util. (\%)} &
\textbf{Morph. F1} \\
\midrule
BPE     & 8,000  & 1.886 & 3.702 & \textbf{0.042} & \textbf{83.70} & \textbf{0.621} \\
BPE     & 16,000 & 1.656 & 4.216 & 0.048 & 67.47 & 0.481 \\
BPE     & 32,000 & 1.489 & 4.689 & 0.053 & 47.25 & 0.441 \\
BPE     & 50,000 & 1.407 & 4.962 & 0.056 & 34.75 & 0.357 \\
BPE     & 64,000 & 1.371 & 5.091 & 0.058 & 28.71 & 0.348 \\
\midrule
Unigram & 8,000  & 1.838 & 3.799 & 0.043 & 81.06 & 0.556 \\
Unigram & 16,000 & 1.629 & 4.287 & 0.049 & 65.28 & 0.475 \\
Unigram & 32,000 & 1.472 & 4.742 & 0.054 & 44.95 & 0.402 \\
Unigram & 50,000 & 1.399 & 4.992 & 0.057 & 32.95 & 0.347 \\
Unigram & 64,000 & \textbf{1.367} & \textbf{5.107} & 0.058 & 27.19 & 0.319 \\
\bottomrule
\end{tabular}%
}
\end{table*}

\FloatBarrier
\subsection{Corpus Cleaning}

After training the tokenizer on the
\textit{stukenov/sozkz-corpus-clean-v3} corpus, I decided to analyze
it and found a number of data-quality issues:

\begin{itemize}[
    leftmargin=1.4em,
    itemsep=2pt,
    topsep=3pt,
    parsep=0pt,
    partopsep=0pt
]
    \item Mixed Latin and Cyrillic characters within words
    (e.g., \texttt{бар} and \texttt{бaр}; the latter contains a
    Latin \texttt{a} instead of a Cyrillic \texttt{а}).

    \item Invisible characters, including zero-width spaces and
    other Unicode artifacts occurring within words.

    \item Extraction artifacts such as \texttt{nWord}.

    \item Spam, including advertisements, gambling-related text,
    and NSFW content.

    \item Exact and near-duplicate content, including repeated
    sentences and paragraphs across documents.

    \item Chinese, Indic, Arabic, and other non-Kazakh scripts in
    the corpus and tokenizer vocabulary.
\end{itemize}

The initial corpus~\cite{tukenov2026sozkz} consisted of approximately 13.46 million documents
collected from 17 source subsets: BELEBELE, CC100, CulturaX, HPLT,
KazParC, KazParC-Sync, KazSAnDRA, MADLAD-400, mC4, Kazakh Books,
Kazakh News, Leipzig, OSCAR, mOSCAR, SIB-200, WikiANN, and Wikipedia.

\paragraph{Stage 1: Normalization and filtering.}
The first stage normalized Unicode characters, removed extraction
artifacts, and filtered corrupted or spam documents. Approximately
13.34 million documents were retained after this stage. Around
31.4\% of the retained documents were modified by at least one
normalization or cleaning operation.

\paragraph{Stage 2: Deduplication.}
The cleaned corpus was subsequently deduplicated using a
MinHash-based procedure~\cite{broder1997minhash} designed to identify both exact and
near-duplicate documents. Of the approximately 13.31 million
documents processed during this stage, 4.65 million were identified
as duplicates and removed. This corresponds to approximately 34.9\%
of the cleaned corpus and resulted in a final dataset containing
approximately 8.66 million documents.

\begin{table}[H]
\centering
\caption{Summary of the corpus cleaning}
\label{tab:corpus-cleaning}
\small
\begin{tabular}{@{}lr@{}}
\toprule
\textbf{Processing stage} & \textbf{Documents} \\
\midrule
Initial corpus              & $\approx 13.46$M \\
After normalization/filtering & $\approx 13.34$M \\
Processed by deduplication  & $\approx 13.31$M \\
Duplicates removed          & $\approx 4.65$M \\
Final corpus                & $\mathbf{\approx 8.66}$M \\
\bottomrule
\end{tabular}
\end{table}
As a result, the cleaned and deduplicated dataset was released on
Hugging Face as \textit{salyamq/kk-corpus-v1}~\cite{tokhtobayev2026corpus}, and the final BPE
tokenizer with a vocabulary size of 32,000 tokens was trained on
this dataset.

\section{Model Architecture}

\subsection{Architecture Overview}

smqBERT~\cite{tokhtobayev2026smqbert} is a compact encoder-only Transformer~\cite{vaswani2017attention} designed for masked
language modeling in Kazakh. The model contains 16 Transformer encoder
layers with a hidden size of 768 and 12 attention heads, resulting in
a head dimension of 64. It supports sequences of up to 8,192 tokens
and contains 100,724,224 trainable parameters.

Unlike the original BERT architecture, smqBERT does not use learned
absolute position embeddings or token-type embeddings. Positional
information is introduced directly into the query and key
representations using rotary position embeddings (RoPE)~\cite{su2021roformer}. The model
also replaces LayerNorm and GELU-based feed-forward layers with
RMSNorm~\cite{zhang2019rmsnorm} and SwiGLU~\cite{shazeer2020glu}, respectively.

The input sequence is first mapped to 768-dimensional token embeddings
using a vocabulary of 32,000 tokens. The embeddings are normalized
using RMSNorm and passed through the encoder stack. A final RMSNorm is
applied to the output of the last encoder layer before masked-token
prediction.

\subsection{Hybrid Local--Global Attention}

To process long sequences efficiently while preserving the ability to
model long-range dependencies, smqBERT combines bidirectional
sliding-window and global self-attention layers. The 16-layer encoder
uses the following attention pattern:
\begin{equation}
    [L,L,G] \times 5 + [L],
\end{equation}
where $L$ denotes sliding-window attention and $G$ denotes global
attention. Consequently, the model contains 11 local-attention layers
and 5 global-attention layers.

Local-attention layers restrict each token to a neighborhood of
approximately 128 tokens, reducing the computational cost of most
encoder layers. Global-attention layers allow every token to attend
to the complete sequence and periodically propagate information
between distant regions of the input.

Each attention module contains 12 heads and uses bias-free query,
key, value, and output projections. RMS normalization is applied
independently to the query and key representation of each attention
head before computing attention scores. Rotary position embeddings
are subsequently applied to the normalized queries and keys.
Separate RoPE base frequencies are used for the two attention types:
$\theta_{\mathrm{local}}=10{,}000$ for sliding-window attention and
$\theta_{\mathrm{global}}=160{,}000$ for global attention.

\subsection{Encoder Block}

smqBERT uses a pre-normalization Transformer block. Let
$\mathbf{H}^{(l)}$ denote the input to encoder layer $l$. The attention
sublayer is computed as
\begin{equation}
\widetilde{\mathbf{H}}^{(l)}
=
\mathbf{H}^{(l)}
+
\operatorname{Attn}^{(l)}
\left(
\operatorname{RMSNorm}
\left(\mathbf{H}^{(l)}\right)
\right).
\end{equation}
The output is then processed by a SwiGLU feed-forward network:
\begin{equation}
\mathbf{H}^{(l+1)}
=
\widetilde{\mathbf{H}}^{(l)}
+
\operatorname{MLP}
\left(
\operatorname{RMSNorm}
\left(\widetilde{\mathbf{H}}^{(l)}\right)
\right).
\end{equation}

The feed-forward sublayer uses an intermediate dimension of 1,024.
Given an input $\mathbf{x}$, it is defined as
\begin{equation}
\operatorname{MLP}(\mathbf{x})
=
\mathbf{W}_{d}
\left[
\operatorname{SiLU}(\mathbf{W}_{g}\mathbf{x})
\odot
(\mathbf{W}_{u}\mathbf{x})
\right],
\end{equation}
where $\mathbf{W}_{g}$ and $\mathbf{W}_{u}$ project the hidden
representation from 768 to 1,024 dimensions, $\odot$ denotes
element-wise multiplication, and $\mathbf{W}_{d}$ projects the gated
representation back to 768 dimensions. Linear biases are omitted in
both the attention and feed-forward sublayers.

\subsection{Masked Language Modeling Head}

The final encoder representations are passed through an MLM prediction
head consisting of a dense projection, a SiLU activation, RMSNorm,
and a vocabulary decoder. The decoder produces logits over the
32,000-token vocabulary. Its weight matrix is tied to the input token
embedding matrix, reducing the number of independent parameters and
sharing lexical representations between the input and output spaces.

\begin{table}[H]
\centering
\caption{Architecture configuration of smqBERT.}
\label{tab:model-configuration}
\small
\begin{tabular}{@{}lr@{}}
\toprule
\textbf{Component} & \textbf{Value} \\
\midrule
Parameters                  & 100,724,224 \\
Encoder layers              & 16 \\
Hidden size                 & 768 \\
Attention heads             & 12 \\
Head dimension              & 64 \\
SwiGLU intermediate size    & 1,024 \\
Vocabulary size             & 32,000 \\
Maximum sequence length     & 8,192 \\
Local / global layers       & 11 / 5 \\
Local attention window      & 128 \\
Local RoPE $\theta$         & 10,000 \\
Global RoPE $\theta$        & 160,000 \\
Normalization               & RMSNorm \\
Input/output embeddings     & Tied \\
\bottomrule
\end{tabular}
\end{table}

\section{Pre-training Setup}

\subsection{Masked Language Modeling and Input Packing}

smqBERT was pre-trained using the masked language modeling (MLM)
objective~\cite{devlin2019bert}. For each training sequence, 22\% of non-special tokens were
selected for prediction. Following the conventional MLM corruption
strategy, 80\% of the selected tokens were replaced with the
\texttt{[MASK]} token, 10\% were replaced with a randomly sampled
vocabulary token, and the remaining 10\% were left unchanged. Special
tokens were excluded from masking. The model was trained to recover
the original token at every selected position using the cross-entropy
loss.

Training examples were constructed as packed sequences of up to 8,192
tokens. Multiple documents were concatenated into a single
padding-free training sequence to increase computational utilization.
Document boundaries were retained using cumulative sequence-length
indices. The attention operation was computed independently for each
document, preventing tokens from attending across unrelated document
boundaries. RoPE position indices were also restarted at the beginning
of every packed document.

To reduce the cost of projecting hidden representations onto the
32,000-token vocabulary, we employed sparse MLM prediction during
pre-training. The prediction head and cross-entropy loss were evaluated
only at selected MLM positions rather than at every input token. This
optimization preserves the MLM objective while substantially reducing
the memory and computational cost of the vocabulary projection for
long sequences.

\subsection{Optimization}

We optimized smqBERT using a hybrid Muon-AdamW~\cite{jordan2024muon,loshchilov2019adamw}. Muon was applied to the
two-dimensional weight matrices within the Transformer encoder,
including the attention and feed-forward projections. Token
embeddings, normalization parameters, biases, and all parameters of
the MLM prediction head were optimized with AdamW.

Of the model's 100,724,224 trainable parameters, 75,497,472 parameters
were assigned to Muon and 25,226,752 to AdamW. The latter group
includes 24,576,000 parameters from the token embedding matrix. Since
the input embeddings and vocabulary decoder share their weights, the
tied decoder matrix does not introduce a second independent parameter
set.

Muon used a learning rate of $2\times10^{-2}$ with Nesterov momentum
of $0.95$. At every optimization step, the momentum-adjusted update
matrices were approximately orthogonalized using five Newton--Schulz
iterations~\cite{jordan2024muon}. The iteration was performed in bfloat16 on CUDA devices
and used the polynomial coefficients
\begin{equation}
(a,b,c)=(3.4445,-4.7750,2.0315).
\end{equation}
AdamW used a learning rate of $3\times10^{-4}$,
$\beta_1=0.9$, $\beta_2=0.95$, and $\epsilon=10^{-10}$.
A decoupled weight decay of $0.01$ was applied to both parameter
groups. The learning rates were linearly warmed up during the first
200 optimization steps.

\subsection{Training Configuration}

Training was performed using mixed bfloat16 precision. Gradient
checkpointing was enabled to reduce activation memory consumption for
the 8,192-token context length. The attention computation used
padding-free variable-length FlashAttention~\cite{dao2023flashattention2} when supported by the
training hardware. This implementation
operates directly on packed token representations and uses cumulative
sequence lengths to isolate individual documents.

The SwiGLU operation was executed using a fused Liger kernel~\cite{hsu2024liger} when
available. In addition, the model was compiled using
\texttt{torch.compile}~\cite{ansel2024pytorch2} with dynamic-shape support. These optimizations
affect training efficiency but do not modify the mathematical
definition of the model. We reserved 1\% of the packed corpus for
validation and used the remaining 99\% for pre-training.

\begin{table}[H]
\centering
\caption{Pre-training configuration of smqBERT}
\label{tab:pretraining-configuration}
\small
\begin{tabular}{@{}lr@{}}
\toprule
\textbf{Hyperparameter} & \textbf{Value} \\
\midrule
Objective                    & MLM \\
Masking probability          & 22\% \\
Mask/random/unchanged        & 80/10/10\% \\
Maximum sequence length      & 8,192 \\
Input construction           & Packed, padding-free \\
Training/validation split    & 99/1\% \\
Precision                    & bfloat16 \\
Optimizer                    & Muon + AdamW \\
Parameters optimized by Muon & 75,497,472 \\
Parameters optimized by AdamW & 25,226,752 \\
Muon learning rate           & $2\times10^{-2}$ \\
Muon momentum                & 0.95 \\
Newton--Schulz iterations    & 5 \\
AdamW learning rate          & $3\times10^{-4}$ \\
AdamW $\beta$                & $(0.9, 0.95)$ \\
AdamW $\epsilon$             & $10^{-10}$ \\
Weight decay                 & 0.01 \\
Warmup steps                 & 200 \\
Gradient checkpointing       & Enabled \\
Sparse MLM prediction        & Enabled \\
Tokens                       &4,525,031,424 (1:44.5)\\
\bottomrule
\end{tabular}
\end{table}

\section{Evaluation}
Six models supporting the Kazakh language were selected: KazBERT~\cite{erlanulu2025kazbert}, mBERT~\cite{devlin2019bert}, XLM-R-base, XLM-R-large~\cite{conneau2020xlmr}, mmBERT-base, and mmBERT-small~\cite{marone2025mmbert}. We compared their performance using the salyamq/kk-news-2026 dataset~\cite{tokhtobayev2026news}, which contains a total of 2,018 documents.

For evaluation, we randomly mask one word in each document and obtain the model's prediction probabilities for the masked token. If the correct word is among the model's top-5 predictions, we assign a score equal to its predicted probability. The final score is calculated as:

$$
\text{Score} = \frac{\sum_{i=1}^{N} \mathbf{1}_{\{\text{correct}_i \in \text{top-5}\}} \cdot P(\text{correct}_i)}{N}
$$

where $N$ is the total number of documents, $P(\text{correct}_i)$ is the probability assigned to the correct word, and $\mathbf{1}_{\{\cdot\}}$ is an indicator function that equals 1 if the correct word is among the top-5 predictions and 0 otherwise.

\begin{figure*}[t!]
    \centering
    \includegraphics[width=0.85\textwidth]{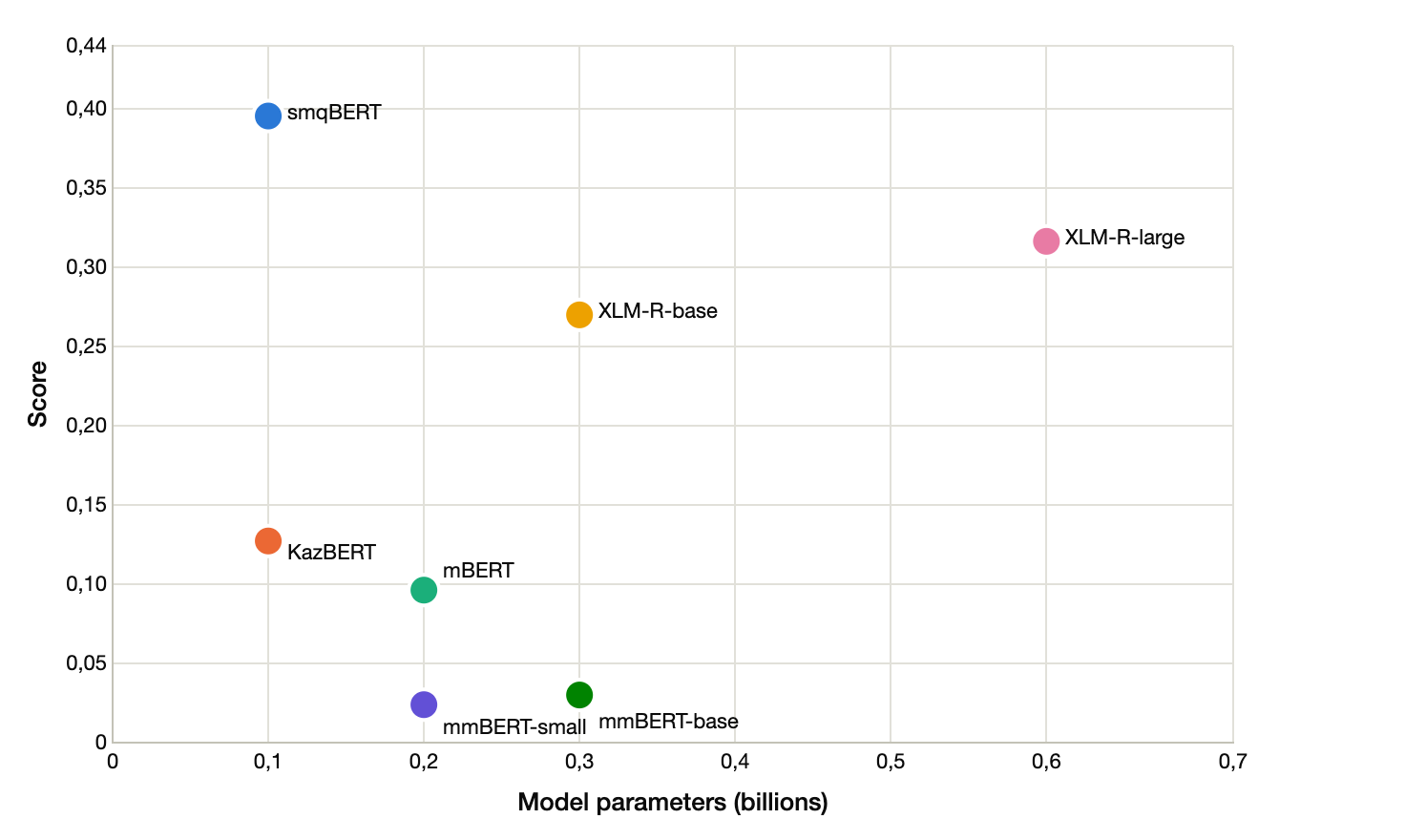}
    \label{fig:eval}
\end{figure*}
\FloatBarrier

\begin{table}[H]
\centering
\caption{Model size and score comparison}
\label{tab:model-scores}
\small
\begin{tabular}{@{}lrr@{}}
\toprule
\textbf{Model} & \textbf{Parameters} & \textbf{Score} \\
\midrule
smqBERT       & 0.1B & 0.3957 \\
KazBERT       & 0.1B & 0.1275 \\
mBERT         & 0.2B & 0.0965 \\
XLM-R-base    & 0.3B & 0.2702 \\
XLM-R-large   & 0.6B & 0.3166 \\
mmBERT-base   & 0.3B & 0.0303 \\
mmBERT-small  & 0.2B & 0.0242 \\
\bottomrule
\end{tabular}
\end{table}

\section{Limitations}

Despite the strong results on the proposed MLM metric, several
limitations should be noted.

\textbf{Evaluation scope.} Our evaluation relies on a single custom
metric computed on one dataset (\textit{salyamq/kk-news-2026}). No standard
downstream benchmarks (e.g., NER, sentiment classification, question
answering) were used to assess the model. As a
result, it remains unclear how the observed MLM gains translate into
performance on practical downstream tasks.

\textbf{Metric design.} The proposed top-5 probability-weighted score
has not been validated against human judgments or existing MLM
evaluation protocols, and its sensitivity to vocabulary size or
tokenizer granularity across compared models has not been analyzed
in isolation.

\textbf{Compute and scale.} Due to computational constraints, we did
not perform ablations isolating the individual contribution of each
architectural component (RoPE, RMSNorm, SwiGLU, local global
attention) relative to a conventional BERT baseline trained on the
same data.

\textbf{Long-context evaluation.} Although smqBERT supports sequences
of up to 8,192 tokens, no experiments specifically evaluate model
behavior at long context lengths; all reported results are obtained
on documents substantially shorter than the maximum supported length.

\section{References}
\renewcommand{\bibsection}{}


\begin{thebibliography}{99}

\bibitem{devlin2019bert} J. Devlin, M.-W. Chang, K. Lee, and K. Toutanova,
``BERT: Pre-training of Deep Bidirectional Transformers for Language Understanding,''
in \textit{Proceedings of NAACL-HLT}, 2019, pp. 4171--4186.
\url{https://aclanthology.org/N19-1423/}

\bibitem{liu2019roberta} Y. Liu, M. Ott, N. Goyal, J. Du, M. Joshi, D. Chen,
O. Levy, M. Lewis, L. Zettlemoyer, and V. Stoyanov,
``RoBERTa: A Robustly Optimized BERT Pretraining Approach,''
arXiv:1907.11692, 2019.
\url{https://arxiv.org/abs/1907.11692}

\bibitem{warner2024modernbert} B. Warner, A. Chaffin, B. Clavié, O. Weller, O. Hallström,
S. Taghadouini, A. Gallagher, R. Biswas, F. Ladhak, T. Aarsen,
N. Cooper, G. Adams, J. Howard, and I. Poli,
``Smarter, Better, Faster, Longer: A Modern Bidirectional Encoder
for Fast, Memory Efficient, and Long Context Finetuning and Inference,''
arXiv:2412.13663, 2024.
\url{https://arxiv.org/abs/2412.13663}

\bibitem{kessikbayeva2014kazakh} G. Kessikbayeva and I. Cicekli,
``Rule Based Morphological Analyzer of Kazakh Language,''
in \textit{Proceedings of the 2014 Joint Meeting of SIGMORPHON
and SIGFSM}, 2014, pp. 46--54.
\url{https://aclanthology.org/W14-2806/}

\bibitem{kudo2018sentencepiece} T. Kudo and J. Richardson,
``SentencePiece: A Simple and Language Independent Subword Tokenizer
and Detokenizer for Neural Text Processing,''
in \textit{Proceedings of EMNLP: System Demonstrations},
2018, pp. 66--71.
\url{https://aclanthology.org/D18-2012/}

\bibitem{sennrich2016bpe} R. Sennrich, B. Haddow, and A. Birch,
``Neural Machine Translation of Rare Words with Subword Units,''
in \textit{Proceedings of ACL}, 2016, pp. 1715--1725.
\url{https://aclanthology.org/P16-1162/}

\bibitem{kudo2018unigram} T. Kudo,
``Subword Regularization: Improving Neural Network Translation Models
with Multiple Subword Candidates,''
in \textit{Proceedings of ACL}, 2018, pp. 66--75.
\url{https://aclanthology.org/P18-1007/}

\bibitem{broder1997minhash} A. Z. Broder,
``On the Resemblance and Containment of Documents,''
in \textit{Proceedings of Compression and Complexity of Sequences},
1997, pp. 21--29.
\url{https://doi.org/10.1109/SEQUEN.1997.666900}

\bibitem{vaswani2017attention} A. Vaswani et al.,
``Attention Is All You Need,''
in \textit{Advances in Neural Information Processing Systems},
vol. 30, 2017.
\url{https://arxiv.org/abs/1706.03762}

\bibitem{su2021roformer} J. Su, Y. Lu, S. Pan, A. Murtadha, B. Wen, and Y. Liu,
``RoFormer: Enhanced Transformer with Rotary Position Embedding,''
arXiv:2104.09864, 2021.
\url{https://arxiv.org/abs/2104.09864}

\bibitem{zhang2019rmsnorm} B. Zhang and R. Sennrich,
``Root Mean Square Layer Normalization,''
arXiv:1910.07467, 2019.
\url{https://arxiv.org/abs/1910.07467}

\bibitem{shazeer2020glu} N. Shazeer,
``GLU Variants Improve Transformer,''
arXiv:2002.05202, 2020.
\url{https://arxiv.org/abs/2002.05202}

\bibitem{loshchilov2019adamw} I. Loshchilov and F. Hutter,
``Decoupled Weight Decay Regularization,''
in \textit{Proceedings of ICLR}, 2019.
\url{https://arxiv.org/abs/1711.05101}

\bibitem{jordan2024muon} K. Jordan et al.,
``Muon: An Optimizer for Hidden Layers in Neural Networks,''
2024.
\url{https://kellerjordan.github.io/posts/muon/}

\bibitem{liu2025muon} J. Liu et al.,
``Muon is Scalable for LLM Training,''
arXiv:2502.16982, 2025.
\url{https://arxiv.org/abs/2502.16982}

\bibitem{dao2023flashattention2} T. Dao,
``FlashAttention-2: Faster Attention with Better Parallelism
and Work Partitioning,''
arXiv:2307.08691, 2023.
\url{https://arxiv.org/abs/2307.08691}

\bibitem{hsu2024liger} P.-L. Hsu et al.,
``Liger Kernel: Efficient Triton Kernels for LLM Training,''
arXiv:2410.10989, 2024.
\url{https://arxiv.org/abs/2410.10989}

\bibitem{ansel2024pytorch2} J. Ansel et al.,
``PyTorch 2: Faster Machine Learning Through Dynamic Python
Bytecode Transformation and Graph Compilation,''
in \textit{Proceedings of ASPLOS}, 2024.
\url{https://pytorch.org/assets/pytorch2-2.pdf}

\bibitem{conneau2020xlmr} A. Conneau et al.,
``Unsupervised Cross-lingual Representation Learning at Scale,''
in \textit{Proceedings of ACL}, 2020, pp. 8440--8451.
\url{https://aclanthology.org/2020.acl-main.747/}

\bibitem{marone2025mmbert} M. Marone, O. Weller, W. Fleshman, E. Yang, D. Lawrie,
and B. Van Durme,
``mmBERT: A Modern Multilingual Encoder with Annealed Language Learning,''
arXiv:2509.06888, 2025.
\url{https://arxiv.org/abs/2509.06888}

\bibitem{erlanulu2025kazbert} Y. G. Erlanulu,
``KazBERT: A Custom BERT Model for the Kazakh Language,''
Zenodo, 2025.
\url{https://doi.org/10.5281/zenodo.15565394}

\bibitem{tokhtobayev2026smqbert} S. Tokhtobayev,
``smqBERT-kk-small,''
Hugging Face model repository, 2026.
\url{https://huggingface.co/salyamq/smqBERT-kk-small}

\bibitem{tokhtobayev2026corpus} S. Tokhtobayev,
``kk-corpus-v1,''
Hugging Face dataset repository, 2026.
\url{https://huggingface.co/datasets/salyamq/kk-corpus-v1}

\bibitem{tokhtobayev2026news} S. Tokhtobayev,
``kk-news-2026,''
Hugging Face dataset repository, 2026.
\url{https://huggingface.co/datasets/salyamq/kk-news-2026}

\bibitem{tukenov2026sozkz} S. Tukenov,
``SozKZ Corpus Clean v3,''
Hugging Face dataset repository, 2026.
\url{https://huggingface.co/datasets/stukenov/sozkz-corpus-clean-v3}

\end{thebibliography}
\end{document}